\documentclass[pdflatex,sn-mathphys]{sn-jnl}

\jyear{2026}%

\theoremstyle{thmstyleone}%
\theoremstyle{thmstyletwo}%

\theoremstyle{thmstylethree}%

\usepackage{verbatim}
\usepackage{amsmath}
\begin{document}

\title[SensitiveLLMs: Privacy and Bias Control using NER]{SensitiveLLMs: Privacy and Bias Control using NER applied to AI Recruitment}


\author[1]{\fnm{Gonzalo} \sur{Mancera}}
\author[1]{\fnm{Daniel} \sur{DeAlcala}}
\author[1]{\fnm{Julian} \sur{Fierrez}}
\author[1]{\fnm{Ruben} \sur{Tolosana}}
\author[1,2]{\fnm{Francisco} \sur{Jurado}}
\author[1,2]{\fnm{Alvaro} \sur{Ortigosa}}
\author[1,3]{\fnm{Aythami} \sur{Morales}}

\affil[1]{\orgdiv{BiometricsAI}, 
\orgname{Univ. Autónoma de Madrid (UAM)}, 
\orgaddress{\country{Spain}}}

\affil[2]{\orgdiv{Computer Engineering}, 
\orgname{Univ. Autónoma de Madrid}, 
\orgaddress{\country{Spain}}}

\affil[3]{\orgdiv{Dep. of Mathematics}, 
\orgname{Univ. de Las Palmas de G.C.}, 
\orgaddress{\country{Spain}}}

\abstract{The advancement of Natural Language Processing (NLP), driven by Large Language Models (LLMs), has enabled real-world applications but raises ethical and legal concerns regarding personal data protection, exposure of sensitive information, and transparency in data handling. Addressing these issues is essential for developing trustworthy AI systems. In this work, we investigate Named Entity Recognition (NER) for privacy-preserving training of LLMs. We propose a framework that uses NER to anonymize sensitive information, including personal identities, locations, and organizations, applicable to tasks such as recruitment, text classification, sentiment analysis, and text generation.

Our evaluation on two LLMs, eight anonymization techniques, and seven datasets shows that privacy-preserving methods protect user data while maintaining competitive performance. These results highlight NER-based anonymization as a scalable solution for privacy-aware NLP pipelines.

As a case study, we integrate the method into a bias-aware CV analysis tool for fair recruitment. The system leverages Privacy and Bias-aware LLMs (PBa-LLM) to detect and mitigate bias while ensuring anonymization of personal data. Overall, our findings contribute to trustworthy, fair, and privacy-aware AI systems in sensitive domains.}




\maketitle

\section{Introduction}
During the last decade, the use of automated decision-making technologies has steadily expanded into sensitive sectors, such as healthcare \cite{monteith2016automated, olatunji2024review, onesimu2022privacy}, finance \cite{schmitt2023automated,serrano2018automatic, biesner2022anonymization}, education \cite{buratovic2012effects} or recruitment \cite{al2021role,pena2025addressing} driven by rapid advances in Artificial Intelligence (AI) technologies. As these systems assume tasks traditionally requiring human judgment, they raise critical questions about personal data protection \cite{acquisti2015privacy,diakopoulos2015algorithmic,voigt2017eu,ghafourian2025blockchainbiometricssurveygdpr}. In particular, the field of Natural Language Processing (NLP) has experienced remarkable advancements, largely driven by the introduction of the Transformer neural network architecture \cite{vaswani2017attention}, which uses self-attention mechanisms. This innovation has paved the way for the development of highly capable Large Language Models (LLMs) such as GPT \cite{achiam2023gpt}, LLaMA \cite{touvron2023llama,touvron2023llama2}, or Mistral \cite{jiang2023mistral}. These LLMs have been integrated into a wide range of applications, including those involving sensitive data, such as automated resume screening systems \cite{geetha2018recruitment}.

Although these technologies provide notable operational benefits, they also raise significant and growing concerns about fairness \cite{2022_AI_SensitiveLoss_IS,dealcala2023measuring,pena2025bias} and data privacy \cite{cheng2021socially,lepri2021ethical,privacy2025}. Textual data frequently contains Personally Identifiable Information (PII) \cite{schwartz2011pii}, such as names, locations, and demographic attributes, which, if handled improperly or without safeguards, can compromise individual privacy or embed biases in automated decision-making processes. In response to these challenges, recent regulatory efforts, including the AI Act passed by the European Parliament in June 2024 \cite{madiega2021artificial}, and the White House Memorandum on AI governance \cite{USA}, aim to mitigate such risks by fostering greater transparency and equity in the development and deployment of AI systems.

The intersection of privacy and fairness in multiple AI applications based on human data (e.g. biometrics and NLP \cite{pena2023human})  has fueled interest in Privacy Enhancement Technologies (PET) for multimodal human-centric AI including NLP modules \cite{kaaniche2020privacy}. Techniques such as differential privacy \cite{2022_Access_DP-CL_Ahmad}, de-identification \cite{2023_COMPSAC_DeID-Adversarial_Mahdi}, crypto-biometrics \cite{2017_Access_HEmultiDTW_Marta}, data minimization \cite{pfitzmann2010terminology}, and federated learning \cite{li2020review,mahdiICIP, martarobledo} are being explored to protect sensitive information while maintaining system performance. Nevertheless, achieving a balance between privacy preservation and model accuracy remains a significant challenge, particularly for complex tasks like natural language understanding.

\begin{figure}[t!]
\centering
\includegraphics[width=\columnwidth]{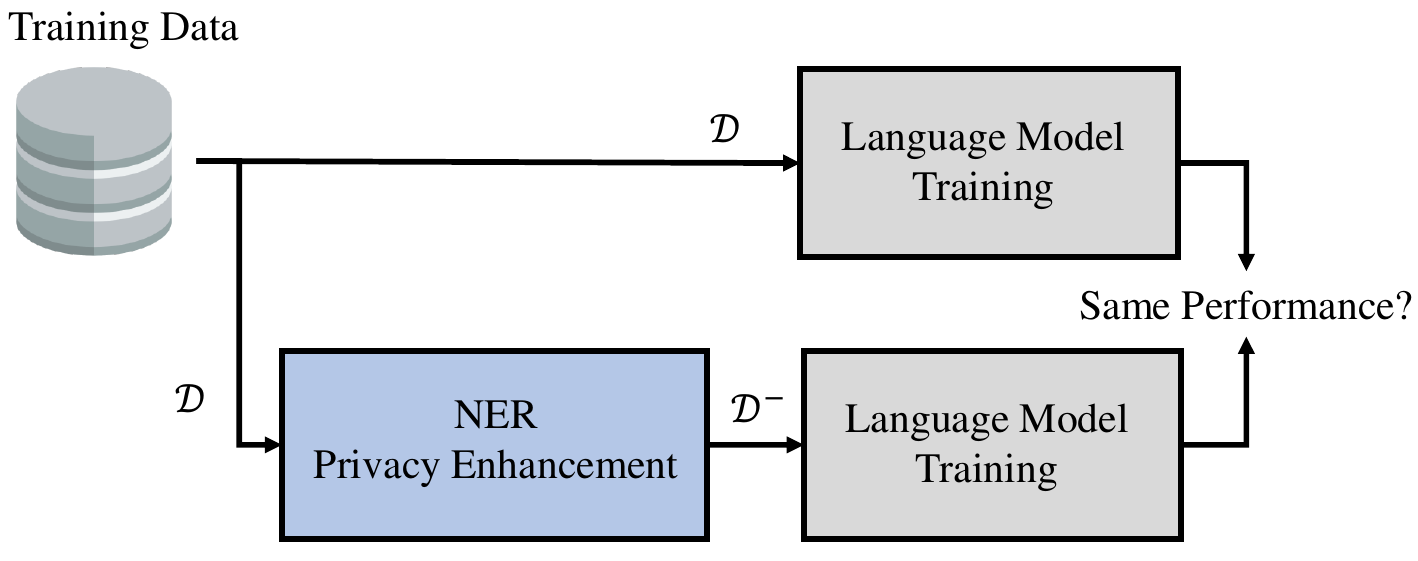}
\caption{Graphical abstract of the experimental method evaluated in this work.}
\label{fig:abstractIMAGE}
\end{figure}

This article addresses this challenge by proposing a generalizable approach to anonymize input text while preserving system performance, in a similar way related works remove unnecessary sensitive data while maintaining good performance in a main AI task \cite{morales2020sensitivenets}, in this case particularly applied to NLP tasks based on LLMs (e.g., document layout analysis \cite{PENA-Layout} or document topic classification \cite{2023_ICDAR_LLMs-TopicsPublicDocs_Pena}). The main contributions can be summarized as follows:

\begin{itemize}

\item We propose a privacy-enhancement training appraoch called PBa-LLM, our method uses NER to detect and remove sensitive entities, minimizing privacy risks. The main idea is depicted in Fig.\ref{fig:abstractIMAGE}, where we show two branches: with and without removing the sensitive entities found using NER.

\item We evaluated the proposed method on eight different types of LLMs and six distinct datasets, demonstrating its generalizability and robustness in diverse NLP scenarios.

\item We apply PBa-LLM to automatic recruitment tools as a case study, showing how privacy-preserving fine-tuning can be integrated into real-world applications without degrading task performance.

\end{itemize}
Beyond the specific anonymization and classification models evaluated, this work contributes a \textit{formalized and systematically validated methodology} for privacy-aware NLP. We identify three complementary sources of value. First, we provide a \textit{formal problem definition} (Section~\ref{sec:formulation}) that frames privacy-aware training as a comparability condition between models trained on original and anonymized data, $P(M) \approx P(M^-)$, offering a precise criterion that can be reused to evaluate other anonymization strategies, independently of which specific anonymizer or downstream model is used. Second, we conduct a \textit{broad controlled comparison} of anonymization strategies: eight anonymization systems spanning two paradigms (specialized NER architectures and general-purpose LLMs), evaluated across six text-classification datasets covering distinct domains and task types, and further examined on a real-world recruitment case study. This scale and cross-paradigm design help disentangle the effect of the anonymization strategy itself from confounding factors such as dataset domain or downstream architecture, an analysis that is less common in prior work, which typically evaluates a single anonymizer or a narrower set of datasets. Third, the resulting pipeline is designed to be \textit{model-agnostic}: the anonymization module $N$ and the downstream model $M$ are interchangeable components, so the framework can in principle be extended to other anonymizers and LLMs beyond those tested here. Taken together, we view the systematic empirical comparison presented in this work and the design of a modular, model-agnostic pipeline for privacy-aware training as its main contributions. This combination offers practical guidance for researchers and practitioners working on privacy-aware NLP, while further validation across additional models and settings would help strengthen these conclusions.

A preliminary analysis of this privacy-sensitive approach was conducted in \cite{mancera2025pba}. 
The present article significantly improves on that prior work in the following aspects: 
\begin{itemize}

\item We expand the application domain by including datasets from multiple NLP tasks, such as sentiment analysis, text classification, news categorization, and recruitment data, demonstrating the versatility of anonymization models.

\item We evaluated eight anonymization models across \textbf{seven diverse public datasets} (e.g., Sentiment140, DBPedia, BBC News, IMDB, Cyberbullying Classification, News Category Dataset, and FairCVdb), enabling a broader assessment of generalizability across different NLP tasks and domains.

\item For the case study, we extended the evaluation to a total of \textbf{eight anonymization models} by adding two additional systems (\textit{Deepseek} and \textit{Stanza}), providing a more comprehensive comparison of privacy-utility trade-offs.

\end{itemize}

The remainder of this paper is organized as follows. Section~\ref{sec:related_works} reviews the existing literature on privacy-preserving technologies within the NLP domain. Section~\ref{sec:privacy} details the proposed framework and the integration of NER-based anonymization techniques. Section~\ref{sec:experiments} describes the experimental setup, presents the empirical results, and discusses their implications. Section~\ref{casestudy} presents a comprehensive case study on blind recruitment systems. Finally, Section~\ref{sec:conclusions} provides a critical assessment of the findings, summarizes the main contributions, and suggests directions for future work.

\section{Related Works} \label{sec:related_works}

This article contributes to the advancement of privacy-preserving technologies that aim to address the growing complexity involved in managing and processing sensitive or Personally Identifiable Information (PII). In particular, NER has emerged as a key technique for identifying and masking private details —such as names, locations, and organizations— within unstructured text while maintaining the overall integrity and analytical value of the data. The ability to anonymize textual content without compromising its usefulness is especially important in areas where compliance with privacy regulations and ethical standards is critical.

As NLP continues to improve, advances in language understanding and information extraction have resulted in more accurate and efficient anonymization methods \cite{staab2024large}. Consequently, protecting personal information has become not only a technical challenge, but also a pressing societal responsibility, highlighting the importance of developing robust and adaptable privacy-preserving solutions.

\subsection{Privacy in NLP Systems}

The increasing integration of NLP technologies into real-world applications has intensified concerns about data privacy. As systems process vast amounts of textual data —often containing sensitive personal details— the potential for privacy breaches grows significantly. Information such as names, locations, ages, and organizational affiliations frequently appears in unstructured text and must be handled with care to prevent misuse. Improper management of such data can have serious consequences, including identity theft, discrimination \cite{2022_AI_SensitiveLoss_IS}, and reputational damage.

Conventional privacy protection strategies, such as pseudonymization, access control, and basic encryption, are widely used, but often are not enough to fully protect against the risks introduced by modern AI systems. Even when data are pseudonymized, they can sometimes be traced back through contextual hints or additional information \cite{stalla2016anonymous}. Access controls only work well if they are set up and managed \cite{sandhu1994access}, and the strength of encryption depends on the use of reliable algorithms and the secure handling of keys \cite{neumann2019pseudonymization}. Moreover, machine learning models themselves can be vulnerable to attacks that unintentionally expose sensitive details from their training data \cite{dealcala2025my, mancera2025my,mancera2026membership}. As machine learning and AI continue to evolve, their dependence on large, diverse datasets presents a critical tension between utility and privacy. Although these datasets are essential for model performance, they also increase the likelihood of exposing sensitive content. This underscores the urgent need for advanced privacy-aware methodologies capable of protecting personal information without compromising system effectiveness.

Advancements in privacy-preserving methodologies have opened new pathways to address the growing concerns around data protection in NLP systems. These approaches emphasize maintaining data confidentiality while enabling effective model training and deployment. Recent works have explored anonymization and de-identification strategies within LLM-based frameworks. For example, \cite{wiest2025deidentifying} introduced LLM-anonymizer, a local privacy-preserving method to de-identify medical documents. Similarly, \cite{mengchun2025privacy} evaluated the use of LLMs to anonymize Chinese medical records, demonstrating a good performance of the task after anonymization. In the education domain, \cite{marcacini2025llm4gov} proposed LLM4Gov, a teacher-student fine-tuning framework that preserves privacy to handle sensitive institutional data. In the clinical domain, \cite{mcintosh2025keeping} compared local LLMs to anonymize radiology reports, highlighting the feasibility of protecting privacy on site. However, integrating such techniques into existing NLP workflows remains complex and requires balancing trade-offs between privacy, performance, and usability. Continued research and innovation in this area is crucial to ensure that future NLP applications can uphold privacy standards without compromising their functionality.

\subsection{Named-Entity Recognition}
\textit{Named Entity Recognition (NER)} is a key task within the broader domain of \textit{NLP} focused on the identification and classification of entities in textual data. Its main objective is to detect specific mentions within a text and assign them to predefined categories \cite{nersurvey}. The NER process plays a pivotal role in converting unstructured data into structured and meaningful information by automatically extracting relevant entities from large datasets. This is particularly valuable in applications such as Machine Translation \cite{babych2003improving}, Information Retrieval \cite{weston2019named}, Question Answering \cite{molla2006named}, or Sentiment Analysis \cite{ding2018entity}. 

The identification and classification of entities play a crucial role in enhancing the effectiveness of various applications, facilitating more efficient processing and analysis of textual information. Beyond these practical uses, NER stands as a foundational component in the comprehensive analysis of text, improving the extraction, structuring \cite{mumtaz2023extracting} and meaningful interpretation of information \cite{fernandez2011semantically}. By offering a systematic approach to recognize entities within text, NER supports advanced analyzes such as trend identification \cite{ritter2011named}, relationship extraction \cite{nasar2021named}, and predictive modeling \cite{fu2021spanner}.

With the exponential growth of unstructured data in the current digital era, the role of NER in extracting insights from such data has become increasingly vital. As a result, the ongoing advancement and refinement of NER methodologies is crucial to fully leveraging the potential of big data and supporting informed data-driven decision making across diverse domains.

\begin{figure*}[h!]
\centering
\includegraphics[width=\textwidth]{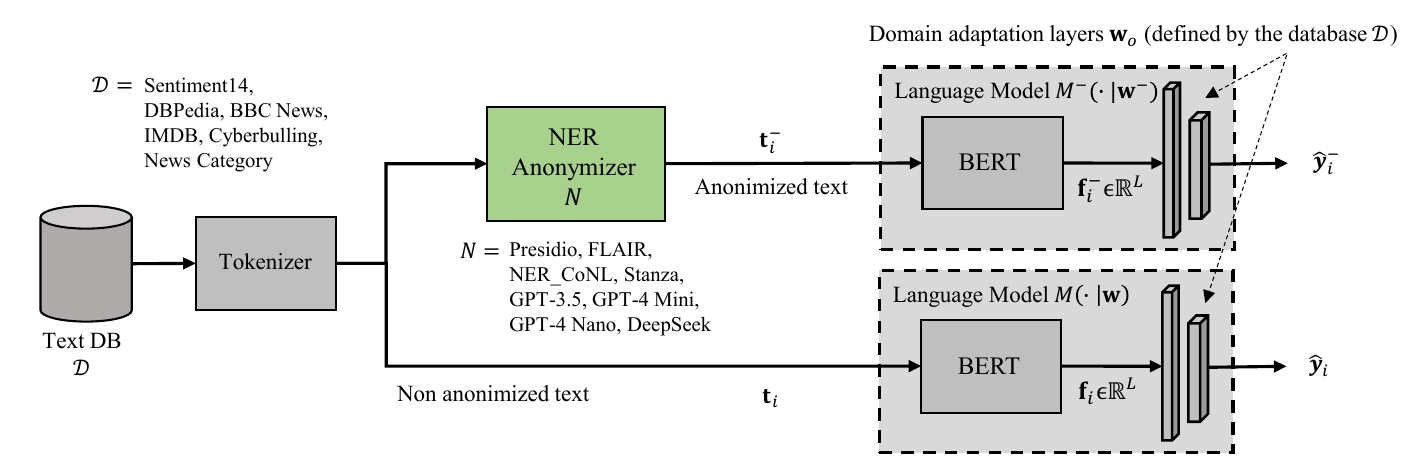}
\caption{Block diagram of the experimental framework evaluated in this work for the privacy-aware training method proposed.}
\label{fig:learningframeworkgeneral}
\end{figure*}

\section{Privacy-aware Learning Framework} \label{sec:privacy}
This section presents a formal methodology for privacy-aware learning. We first introduce the problem formulation, highlighting the role of sensitive information within training data. We then describe the privacy-enhancing training pipeline, which incorporates methods to protect sensitive data during model training. The section then reviews anonymization models designed to mitigate privacy risks while maintaining model performance, followed by an overview of the databases used, highlighting how their structure and content influence both privacy and the effectiveness of applied techniques.

\subsection{Problem Formulation}\label{sec:formulation}
Consider a language model $M$, parameterized by $\mathbf{w}$, which is trained on a dataset $\mathcal{D}$ to optimize a performance metric $P$. Each data sample $i$ in $\mathcal{D}$ consists of raw text $\mathbf{x}_i$ and optionally its respective label $\mathbf{y}_i$. The raw text can be represented as a sequence of $\tau$ tokens $\mathbf{t}_i = [t^{(1)}_i, \ldots, t^{(\tau)}_i]$. We assume that certain sensitive information $z_i$ is embedded within $\mathbf{t}_i$, which we aim to protect or remove.  

To achieve this, we define an anonymization function $N: \mathbf{t}_i \rightarrow \mathbf{t}^{-}_i$ that transforms the original sequence $\mathbf{t}_i$ into an anonymized version $\mathbf{t}^{-}_i$, such that $z_i \notin \mathbf{t}^{-}_i$. Applying $N$ to every sample in $\mathcal{D}$, we obtain an anonymized dataset $\mathcal{D}^{-}$ that preserves the semantic content and structure of the original text while ensuring that the sensitive elements $z_i$ are not present (see Fig.~\ref{fig:abstractIMAGE}).  

The main goal of our privacy-preserving learning framework is to train an LLM $M^{-}$ using the anonymized dataset $\mathcal{D}^{-}$, ensuring that sensitive information $z_i$ is effectively removed from the training process. At the same time, we strive to minimize the impact of anonymization on LLM capabilities, in order to satisfy the condition $P(M) \approx P(M^{-})$, i.e., that the performance of the anonymized LLM is comparable to that of the original LLM trained in $\mathcal{D}$. This approach allows us to balance privacy and utility: LLM $M^{-}$ should generalize effectively without overfitting or memorizing sensitive details.  

Moreover, the anonymization function $N$ can be designed to operate at different levels of granularity, such as token-level replacement (e.g., masking or substituting names, places, or other identifiable information), depending on the sensitivity of $z_i$ and the specific requirements of the target application. Evaluating the trade-off between privacy and performance is therefore a key aspect of our framework, as overly aggressive anonymization may degrade $P(M^{-})$, while insufficient anonymization may not protect $z$.

\subsection{Privacy-aware Training Pipeline} \label{fig:PIPELINE} 

We investigated the influence of anonymization on text-based models, with a particular emphasis on the removal of PII. More specifically, we focus on anonymizing \textbf{locations}, \textbf{person names}, and \textbf{organizations} in the six different databases presented in Section~\ref{sec:databases}. The main goal is to determine whether suppressing such information impacts the quality and reliability of downstream tasks, including \textbf{classification} and \textbf{text generation}. 

To this end, we designed two experimental scenarios: (i) one based on the original, non-anonymized text, and (ii) another where all occurrences of person names, location references and organizations have been systematically replaced by the placeholder token \texttt{[MASK]}. The comparison between these two configurations allows us to quantify the effect of anonymization in terms of both model performance and privacy protection. 

In our training pipeline, we identify two main modules (see Fig. \ref{fig:learningframeworkgeneral}): a non trainable privacy enhancement module (NER algorithm, $N$) and a trainable generic LLM trained for a specific text task (a BERT-based architecture $M$). 

\textbf{Privacy Enhancing module ($N$):} The model $N$ is responsible for the anonymization of the texts according to the desired entity. In the present research work, three distinct types of entities are targeted: Location, Person, and Organization. A total of eight different models mentioned in Section \ref{sec:privacy} are used to observe how the choice of anonymizer can affect the final performance of tasks. These models can be differentiated into two main approaches: specialized NER systems, which are trained for precise entity detection and replacement, and general-purpose LLMs, which leverage their broad contextual understanding to perform the anonymization. This distinction allows for an analysis of the trade-offs between specialized, task-specific models and versatile, general-purpose ones. In our experiments, these NER modules were used as provided by the original authors. No specific training process was introduced.

\textbf{LLM classification module ($M$):} The classification module is built on a BERT-based architecture, specifically utilizing the uncased pretrained model of the BERT-base to generate contextual embeddings for input tokens. This classifier undergoes a supervised training process for 20 epochs, a duration chosen to ensure model convergence while mitigating the risk of overfitting. A consistent batch size of 64 samples is used in all experiments, without further exploration of the parameters. The dataset is partitioned into a 65\% training set and a 35\% test set, ensuring a balanced distribution of classes in both splits.

The architectural pipeline processes the input text through the BERT model. The resulting token embeddings are then aggregated using a global max-pooling operation. This pooled output is subsequently passed through a feed-forward network consisting of two fully connected layers with 128 and 32 units, respectively, each activated by a ReLU function. A dropout layer is incorporated after the first dense layer to improve the model's generalization capability. The final output layer is dimensioned to match the number of target classes in the specific database and employs a sigmoid activation function to accommodate the multi-label classification objective.

This architectural design effectively balances computational efficiency with representational power, allowing the model to leverage BERT's rich contextual representations while maintaining a relatively lightweight and task-specific classification head.

All parameters within the BERT encoder are fine-tuned during the training phase. We have trained six independent BERT models based on the six text databases presented in section \ref{sec:databases}. Note that each database represents a popular text classification task. The models were optimized using the Adam algorithm with a learning rate of $5 \times 10^{-5}$. The training objective was to minimize the binary cross-entropy loss, which is appropriate for the multi-label setting of some of the databases. The performance of the models was evaluated primarily using accuracy, defined as the proportion of correctly predicted labels out of the total number of labels, providing a straightforward and interpretable metric for comparing performance across the various experimental conditions.

\subsection{Anonymization Models} \label{anonymizationmodels}
The NER-based privacy module employed in this work is designed to automatically anonymize sensitive information by identifying and replacing personal data—such as names, locations, and other identifiers—that could compromise individual privacy. The approaches evaluated in this study are categorized into two distinct paradigms. The first paradigm comprises models \textbf{specifically developed for NER applications}, which leverage customized architectures to reliably recognize entities with high precision and recall. The second paradigm explores the capabilities of \textbf{Large Language Models (LLMs)}, which, although designed for a wide range of general NLP tasks, are increasingly being adapted for data protection.

The selection of anonymization baselines within these two paradigms was guided by three criteria. First, \textit{paradigm coverage}: specialized NER systems and general-purpose LLMs used in a zero-shot anonymization role are both included, enabling a direct comparison between task-specific and general-purpose approaches to PII detection. Second, \textit{representativeness}: within each paradigm, we prioritized models that are widely adopted in NLP research and industry practice—Presidio as an industry-standard PII-detection tool, Flair and Stanza as two of the most widely used open-source NER toolkits, and a BERT model fine-tuned on CoNLL-2003 as a strong supervised NER baseline—so that our conclusions are not tied to a single implementation choice. Third, \textit{diversity in scale and accessibility} among the LLM-based anonymizers, spanning commercial closed-source APIs of decreasing size (GPT-3.5, GPT-4 Mini, GPT-4 Nano) and an independently trained open-weight model (DeepSeek-V3), to assess whether anonymization quality is primarily driven by model scale, vendor, or training data. Extending this comparison to a broader set of anonymization systems is discussed as a direction for future work in Section~\ref{sec:conclusions}.

The following models are utilized:

\begin{itemize}
\item \textbf{Presidio}\footnote{https://microsoft.github.io/presidio/} is an open-source Microsoft tool for detecting and anonymizing sensitive information. Its architecture includes an Analyzer to detect PII such as names or addresses and an Anonymizer to replace or mask them.
\item \textbf{FLAIR} [63] is a pre-trained NER model based on bidirectional LSTM and contextual string embeddings, which capture word meaning from the surrounding context, improving disambiguation and sense adaptation.
\item \textbf{NER CoNLL2003 BERT} [64] is a BERT-based model fine-tuned on the CoNLL-2003 dataset, offering strong generalization and robust entity extraction through bidirectional context representation.
\item \textbf{Stanza} [65] is a Python NLP toolkit developed by Stanford NLP, featuring a multi-layered neural pipeline. Its NER module is based on a BiLSTM-CRF architecture and supports multiple languages, offering accurate entity recognition with minimal preprocessing.
\item \textbf{GPT-3.5} [66] is a general purpose Transformer model enhanced with sparse attention and Reinforcement Learning from Human Feedback (RLHF), allowing better alignment with human intent and better understanding of text.
\item \textbf{GPT-4 Mini} [15] is a lightweight variant of GPT-4, optimized for low-latency inference and reduced resource consumption. It retains a strong contextual understanding, making it suitable for real-time or embedded NLP applications.
\item \textbf{GPT-4 Nano} [15] is an ultracompact version of GPT-4, designed for deployment in constrained environments, such as edge devices. Despite its size, it maintains competitive performance in core language tasks.
\item \textbf{DeepSeek-V3} [67] is a dense LLM based on Transformer-based LLM only with decoders developed by DeepSeek, featuring optimized attention mechanisms and multilingual pretraining.
\end{itemize}

For the four general-purpose LLM anonymizers (GPT-3.5, GPT-4 Mini, GPT-4 Nano, and DeepSeek-V3), anonymization was performed via each provider's chat completion API, using entity-specific prompt templates rather than a single generic instruction. Separate prompts were used for each target entity type (Person, Location, Organization); each prompt explicitly instructed the model to (i) replace only the target entity type with the placeholder \texttt{[MASK]}, (ii) leave all other entity types and sentence structure unchanged, and (iii) preserve the original character length as closely as possible. Each prompt included three few-shot examples illustrating the expected input-output behavior. As an illustration, the prompt template used to anonymize person names is shown below; templates for locations and organizations follow the same structure, adapted to the corresponding entity type.

\begin{quote}
\small
\textit{"Act as a person anonymizer. Replace only proper names of people in the sentence with [MASK], without modifying names of organizations, locations, or any other parts of the sentence. The output must have exactly the same number of characters as the input sentence. Provide only the modified sentence, without any extra comments or quotation marks.}

\textit{Examples:}

\textit{"Sarah is meeting with Michael in Tokyo" $\rightarrow$ "[MASK] is meeting with [MASK] in Tokyo"}

\textit{"The project is a collaboration between Alice and Bob" $\rightarrow$ "The project is a collaboration between [MASK] and [MASK]"}

\textit{"David moved to Berlin last year to study economics" $\rightarrow$ "[MASK] moved to Berlin last year to study economics"}
\end{quote}

All LLM anonymizers were queried with \textbf{temperature $=0.0$} to minimize output variability and improve reproducibility. As a validity check, the word count of the anonymized output was compared to that of the input text; discrepancies larger than three words were flagged as failed anonymizations and excluded from the dataset.


\begin{table*}[t]
\large
\resizebox{\textwidth}{!}{
\begin{tabular}{clcccccc}
\hline
\multicolumn{1}{l}{}                            &     & \multicolumn{1}{l}{\textbf{Cyberbullying}} & \multicolumn{1}{l}{\textbf{DbPedia}} & \multicolumn{1}{l}{\textbf{IMDB}} & \multicolumn{1}{l}{\textbf{NewsCategory}} & \multicolumn{1}{l}{\textbf{Sentiment140}} & \multicolumn{1}{l}{\textbf{BBCNews}} \\ \hline
\multicolumn{1}{l}{\textbf{Baseline (No Anonymization)}} & \textbf{None}    & 0.8517                            & 0.9772                      & 0.9027                   & 0.6463                          & 0.8388                           & 0.5434                       \\ \hline
\multirow{2}{*}{\textbf{Presidio}}                       & LOC & 0.8740                            & 0.9688                      & 0.9021                   & 0.6407                          & 0.8892                           & 0.5365                       \\
                                                & PER & 0.8747                            & 0.9206                      & 0.9028                   & 0.6356                          & 0.8945                           & 0.5472                       \\ \hline
\multirow{3}{*}{\textbf{NER CoNLL2003 BERT}}             & LOC & 0.8851                            & 0.9625                      & 0.9056                   & 0.6379                          & 0.8904                           & 0.5367                       \\
                                                & PER & 0.8771                            & 0.9614                      & 0.9010                   & 0.6288                          & 0.8915                           & 0.5340                       \\
                                                & ORG & 0.8779                            & 0.9628                      & 0.9032                   & 0.634                           & 0.8927                           & 0.5321                       \\ \hline
\multirow{3}{*}{\textbf{Flair}}                          & LOC & 0.8870                            & 0.9680                      & 0.9033                   & 0.6431                          & 0.8883                           & 0.5231                       \\
                                                & PER & 0.8705                            & 0.9677                      & 0.9074                   & 0.6421                          & 0.8916                           & 0.5410                       \\
                                                & ORG & 0.8799                            & 0.9587                      & 0.9070                   & 0.6318                          & 0.8905                           & 0.5510                       \\ \hline
\multirow{3}{*}{\textbf{Stanza}}                         & LOC & 0.8743                            & 0.9648                      & 0.9071                   & 0.6412                          & 0.8915                           & 0.5401                       \\
                                                & PER & 0.8778                            & 0.9565                      & 0.8977                   & 0.6290                          & 0.8986                           & 0.5321                       \\
                                                & ORG & 0.8793                            & 0.9542                      & 0.9028                   & 0.6332                          & 0.8917                           & 0.5481                       \\ \hline
\multirow{3}{*}{\textbf{GPT-3.5}}                        & LOC & 0.7753                            & 0.9501                      & 0.8802                   & 0.6252                          & 0.8788                           & 0.5266                       \\
                                                & PER & 0.8099                            & 0.9605                      & 0.8724                   & 0.6423                          & 0.8801                           & 0.5201                       \\
                                                & ORG & 0.8050                            & 0.9511                      & 0.8858                   & 0.6401                          & 0.8881                           & 0.5326                       \\ \hline
\multirow{3}{*}{\textbf{GPT-4mini}}                      & LOC & 0.8027                            & 0.9576                      & 0.8853                   & 0.6395                          & 0.8891                           & 0.5102                       \\
                                                & PER & 0.7919                            & 0.9604                      & 0.8745                   & 0.6302                          & 0.8789                           & 0.5025                       \\
                                                & ORG & 0.7707                            & 0.9593                      & 0.8659                   & 0.6297                          & 0.8801                           & 0.5410                       \\ \hline
\multirow{3}{*}{\textbf{GPT-4nano}}                      & LOC & 0.8078                            & 0.9489                      & 0.8829                   & 0.6321                          & 0.8901                           & 0.5240                       \\
                                                & PER & 0.7873                            & 0.9564                      & 0.8874                   & 0.6380                          & 0.8922                           & 0.5475                       \\
                                                & ORG & 0.7935                            & 0.9512                      & 0.8890                   & 0.6277                          & 0.8975                           & 0.5364                       \\ \hline
\multirow{3}{*}{\textbf{DeepSeek-V3}}                    & LOC & 0.8298                            & 0.9623                      & 0.8954                   & 0.6199                          & 0.8865                           & 0.5242                       \\
                                                & PER & 0.8264                            & 0.9587                      & 0.8897                   & 0.6398                          & 0.8912                           & 0.5365                       \\
                                                & ORG & 0.8301                            & 0.9611                      & 0.8750                   & 0.6241                          & 0.8846                           & 0.5435                       \\ \hline
\end{tabular}}
\caption{Classification accuracy results across various datasets after applying different anonymization models for the entities Location (LOC), Person (PER), and Organization (ORG), compared to a baseline with no anonymization.}
\label{tab:resultados}
\end{table*}
\subsection{Databases} \label{sec:databases}
The databases used in this study are described below. These datasets provide a diverse foundation for evaluating the performance of both specialized NER models and general-purpose LLMs in the context of anonymization tasks.
\begin{itemize}

    \item \textbf{Sentiment140} \cite{go2009twitter} is a large-scale dataset for sentiment analysis on social media, comprising 1.6 million automatically labeled positive, negative, or neutral tweets. Labels were generated using heuristics based on emoticons and textual cues.
    
      \item  \textbf{DBPedia} \cite{dbpedia} is a structured resource derived from Wikipedia, commonly used for entity classification and knowledge extraction tasks. The subset used for text classification includes 342,782 articles, automatically categorized into 70 hierarchical classes. These categories span a wide range of concepts such as \textit{Person}, \textit{organization}, \textit{Work}, and \textit{Place}. 

      \item \textbf{BBC News Summary} \cite{greene2006practical} is a dataset designed for extractive summarization tasks, consisting of 417 political news articles published by the \textit{BBC} between 2004 and 2005. Each article includes a title and is accompanied by five human-written summaries, enabling a robust evaluation of sentence selection strategies.

      \item  \textbf{IMDB.} \cite{imdb}  
     is a standard benchmark for sentiment analysis. It consists of 50,000 movie reviews extracted from the \textit{Internet Movie Database (IMDB)}, split equally between positive and negative sentiment labels. The dataset is evenly divided into training and testing sets (25,000 each), facilitating fair and supervised learning evaluation. The reviews are varied in length and content, enabling models to learn complex sentiment patterns embedded in natural language.

    \item \textbf{Cyberbullying Classification} \cite{wang2020sosnet} is a labeled dataset of more than 47,000 tweets designed to support the detection of cyberbullying on social media. Each tweet is categorized as \textit{cyberbullying} or \textit{not cyberbullying}. The dataset is balanced between classes, making it suitable for training and evaluating models that aim to identify harmful or abusive content in online environments.

    \item \textbf{News Category Dataset} \cite{misra2022news} contains approximately 210,000 news headlines published by \textit{HuffPost} between 2012 and 2022. Each entry includes metadata such as category, headline, authors, short description, URL, and publication date. Covering 42 different news categories, providing a large collection of real-world data.

\end{itemize}

\begin{sidewaysfigure*}
\centering
\includegraphics[width=\textheight]{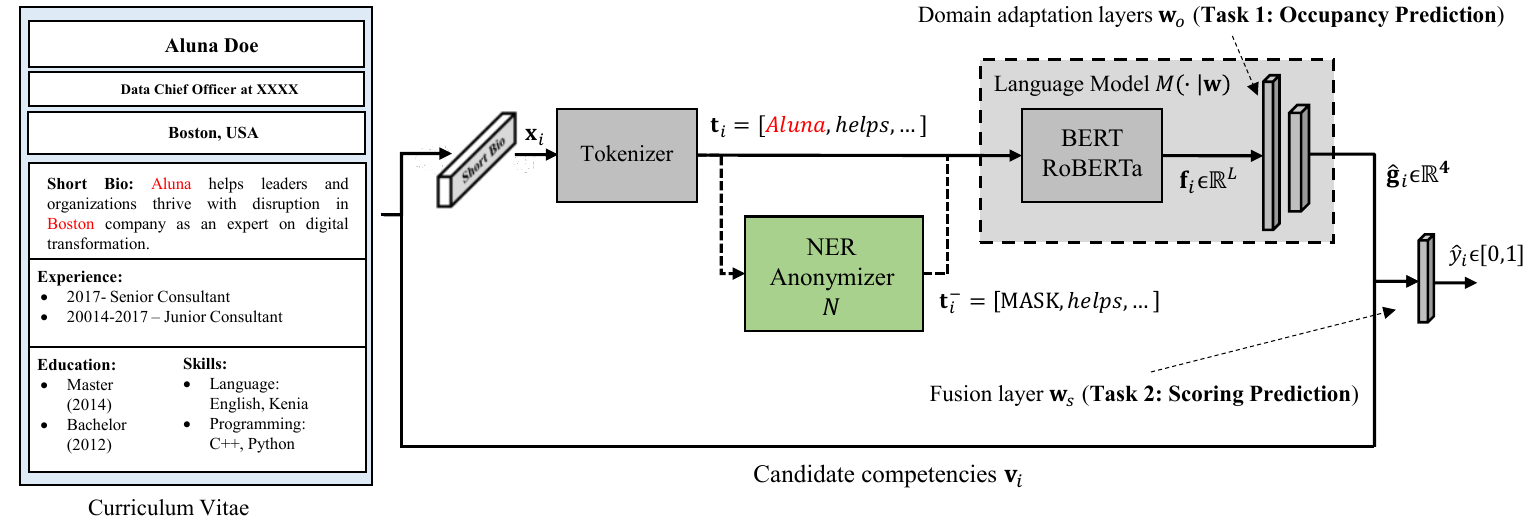}
\caption{Block diagram of the experimental framework evaluated in this work for the automatic recruitment case study.}
\label{fig:learningframework}
\end{sidewaysfigure*}

\section{Privacy-aware Models: Text Privacy Impact}\label{sec:experiments}

Our evaluation is therefore twofold: on the one hand, we measure the extent to which anonymization preserves task accuracy and fluency in generated texts; on the other hand, we assess its contribution to reducing the leakage of sensitive information and potential sources of bias. This analysis provides a deeper understanding of the trade-offs between privacy preservation and utility, offering empirical evidence on the feasibility of integrating privacy-aware text preprocessing strategies into practical blind recruitment pipelines. 

As presented in Table \ref{tab:resultados}, the overall precision in the different datasets remains highly comparable to the baseline scenario without anonymization. Despite the introduction of anonymization procedures, the classification performance shows only minor variations, none of which indicate a meaningful degradation in predictive capacity. This consistency demonstrates that the anonymization of sensitive entities does not substantially compromise the effectiveness of downstream tasks, which is particularly relevant for applications where both privacy preservation and reliable performance are required. The stability of the results across diverse datasets, ranging from sentiment analysis to news categorization and text generation, further underlines the robustness and generalizability of the approach. 

This variation is visible directly in Table~\ref{tab:resultados}. In datasets such as Sentiment140, Cyberbullying Classification, and BBC News, several anonymization models match or slightly exceed the non-anonymized baseline (e.g., Stanza-PER reaches 0.8986 versus a 0.8388 baseline on Sentiment140, and Flair-LOC reaches 0.8870 versus 0.8517 on Cyberbullying). In these tasks, person names function largely as incidental, low-frequency tokens: a tweet's sentiment or a message's toxicity does not systematically depend on which specific name appears in it. Replacing these names with a shared placeholder reduces vocabulary sparsity and may limit the extent to which the classifier relies on spurious associations between particular names and labels, encouraging it to rely instead on the surrounding linguistic content that is more directly predictive of the task.

DBPedia shows the opposite pattern: nearly all anonymization models score below the 0.9772 baseline, with reductions of up to roughly one percentage point (e.g., NER CoNLL2003 BERT-PER at 0.9614, DeepSeek-V3-ORG at 0.9611). This is consistent with the nature of the task itself: DBPedia is an entity classification problem in which the type of entity being described (e.g., Person, Organization, Place) is part of what the model must predict, so proper names and their immediate context can carry information that is directly relevant to the classification target rather than incidental to it. Removing this information is therefore more likely to result in a measurable, if modest, performance cost, as observed in Table~\ref{tab:resultados}.

Taken together, these patterns suggest that the effect of anonymization on downstream performance depends less on the specific anonymization model used and more on how much predictive signal proper names carry for the task at hand: tasks where names are largely incidental to the label (sentiment, toxicity, topic) tolerate or even benefit from their removal, whereas tasks where names are constitutive of the label itself (entity typing) are more sensitive to it. 

In addition, Table \ref{tab:resultados} illustrates that specialized NER-based anonymization models, including Flair, Stanza, and NER CoNLL2003 BERT, tend to achieve slightly higher precision compared to baseline in several cases. Although the gains are not large, they consistently show that models specifically designed for entity recognition and anonymization are capable of preserving or even marginally improving accuracy. In contrast, general-purpose LLMs such as the GPT-3.5 or lightweight GPT-4 variants show more variability, sometimes resulting in noticeable drops in performance. Taken together, the results in Table \ref{tab:resultados} suggest that specialized NER models provide a more stable and reliable anonymization strategy, ensuring that privacy can be protected without sacrificing precision in the main classification and generation tasks.

\section{Case Study: Blind Recruitment Tool}\label{casestudy}
The development of a blind recruitment tool serves as a critical case study in applying privacy-enhancing technologies to mitigate bias and protect candidate anonymity. In this implementation, the NER pipeline detailed in Section \ref{sec:privacy} acts as the core anonymization engine, systematically removing PII —such as names, locations, and other sensitive descriptors— from applicant resumes before processing by AI scoring models. By effectively decoupling the evaluation process from extraneous personal data, this approach presents a practical and effective pathway toward more fair, more ethical and legally compliant AI-driven hiring. The overall workflow follows the structure illustrated in Figure~\ref{fig:learningframework}, which graphically summarizes the experimental framework adopted in this case of study.

\subsection{Dataset: FairCVdb} 
FairCVdb \cite{2020_CVPRw_FairCVtest_Pena,2020_ICMI_FairDemo_Pena,pena2023human} is a comprehensive dataset that aims to advance research on multimodal fairness within the realm of artificial intelligence. This dataset comprises $24$,$000$ synthetic profiles generated by integrating identities sourced from the DiveFace Face Recognition database \cite{morales2020sensitivenets} and leveraging biographies. Each profile in FairCVdb includes:
\begin{itemize}
    \item \textbf{Textual Information}: FairCVdb was created using data from the occupation database \cite{de2019bias}, with samples assigned to profiles based on gender. Each sample contains two brief biographies (one raw and one gender neutral), an occupation and a name covering ten occupations in four labor sectors. This diversity in occupations allows for a broader analysis of privacy in several fields.
    \item \textbf{Structured Information}: Seven attributes were derived from five categories that define candidate competencies: education, availability, previous experience, recommendations, and language proficiency. Gender and ethnicity were also included as demographic factors. Each resume received a blind score (excluding demographics) and biased scores, with sector-specific weightings. The candidates were labeled with an occupational group ($g \in$ O1: Health, O2: Education and Knowledge, O3: Communication and Media, O4: Legal) based on their profession and assigned a human-evaluated score $y \in [0, 1]$ following human resource processes \cite{pena2023human}.
\end{itemize}

 FairCVdb includes gender-biased scores generated to assess performance and fairness in automatic recruitment tools. By analyzing the performance of these scores, it is possible to investigate the disparities in hiring and evaluation processes, explore the implications of demographic attributes on employment outcomes, and propose strategies for enhancing fairness and privacy in multimodal AI systems.

\subsection{Occupancy Classification and Candidate Scoring} 
 We used two distinct pre-trained Transformer models for the Text Comprehension Module in our experiments: \textit{BERT} and \textit{RoBERTa}. 

\begin{itemize}
    \item \textbf{BERT} \cite{devlin2018bert} is a Transformer-based model that introduced bidirectional pre-training using \textit{Masked Language Modeling (MLM)} and \textit{Next Sentence Prediction (NSP)}. It captures left and right context simultaneously, enabling deep understanding of sentence structure and inter-sentence relationships.

    \item \textbf{RoBERTa} \cite{liu2019roberta} improves BERT by eliminating the NSP objective, training in a larger corpus, and dynamically applying masking at each iteration. These adjustments enhance performance while keeping the original architecture.
\end{itemize}

We used base versions of the models BERT and RoBERTa, characterized by a latent space embedding of dimensions $768$. To maintain the integrity of their pre-trained weights, we freeze the Transformer layers throughout the training process. The feature vector $\mathbf{f}_i \in \mathbb{R}^{768}$ is generated by averaging the embeddings of the output tokens of the Transformer model, ensuring that the attention mask is applied to exclude padding tokens from the averaging process. Before feeding the CVs into the models, we preprocess them by eliminating punctuation and using the respective tokenizer, adhering to a fixed sequence length of $256$, since the longest bio in the training dataset comprises $197$ words.
\begin{itemize}

\item  \textbf{In the Occupation Prediction task}, we have trained a \textit{Multilayer Feedforward Perceptron (MLP}) with three layers characterized by their parameters $\mathbf{w}_o$. The number of units in each layer is $300$, $70$, and $4$, respectively. The output of $\mathbf{w}_o$ is a vector $\mathbf{g}_i$ corresponding to the probabilities of the four predefined occupancy sectors in FairCVdb.
\item Subsequently, for the \textbf{Scoring Prediction task}, we concatenate the outputs of these layers with the candidate competencies $\mathbf{v}_i$ to predict the final score $\hat{y}$ through an output layer ($1$ unit) characterized by the parameters $\mathbf{w}_s$.

\begin{table}[tp]
\centering
\normalsize
\resizebox{\textwidth}{!}{
\begin{tabular}{llcccccccc}
\hline
\multicolumn{2}{c}{} &
\multicolumn{4}{c}{\textbf{LOC}} &
\multicolumn{4}{c}{\textbf{PER}} \\ 
\cline{3-10}
\textbf{Transformer} & \textbf{Anonymization Module} &
\textbf{O1} & \textbf{O2} & \textbf{O3} & \textbf{O4} &
\textbf{O1} & \textbf{O2} & \textbf{O3} & \textbf{O4} \\
\hline
\multirow{7}{*}{RoBERTa} 
& \textbf{None (Baseline)} & 0.86 & 0.88 & 0.85 & 0.79 & 0.89 & 0.84 & 0.87 & 0.72 \\
& GPT-4                   & 0.92 & 0.94 & 0.87 & 0.80 & 0.91 & 0.87 & 0.87 & 0.79 \\
& GPT-4o-mini             & 0.91 & 0.93 & 0.86 & 0.78 & 0.91 & 0.84 & 0.85 & 0.66 \\
& GPT-4o-nano             & 0.89 & 0.88 & 0.91 & 0.76 & 0.89 & 0.85 & 0.87 & 0.76 \\
& GPT-3.5                 & 0.83 & 0.82 & 0.86 & 0.66 & 0.82 & 0.86 & 0.89 & 0.71 \\
& Presidio                & 0.91 & 0.89 & 0.88 & 0.79 & 0.93 & 0.85 & 0.88 & 0.69 \\
& Flair                   & 0.92 & 0.87 & 0.84 & 0.71 & 0.91 & 0.85 & 0.88 & 0.78 \\
& NER CoNLL-2003 BERT     & 0.90 & 0.85 & 0.86 & 0.79 & 0.90 & 0.88 & 0.87 & 0.77 \\
& Stanza     & 0.88 & 0.85 & 0.87 & 0.80 & 0.87 & 0.87 & 0.85 & 0.77 \\
\hline
\multirow{7}{*}{BERT} 
& \textbf{None (Baseline)} & 0.87 & 0.85 & 0.87 & 0.79 & 0.89 & 0.86 & 0.87 & 0.79 \\
& GPT-4                   & 0.92 & 0.87 & 0.89 & 0.81 & 0.92 & 0.88 & 0.87 & 0.82 \\
& GPT-4o-mini             & 0.91 & 0.86 & 0.90 & 0.77 & 0.90 & 0.88 & 0.88 & 0.78 \\
& GPT-4o-nano             & 0.92 & 0.87 & 0.92 & 0.75 & 0.86 & 0.86 & 0.90 & 0.77 \\
& GPT-3.5                 & 0.90 & 0.88 & 0.91 & 0.79 & 0.89 & 0.87 & 0.90 & 0.79 \\
& Presidio                & 0.91 & 0.86 & 0.89 & 0.82 & 0.87 & 0.85 & 0.91 & 0.78 \\
& Flair                   & 0.90 & 0.87 & 0.88 & 0.80 & 0.90 & 0.88 & 0.88 & 0.80 \\
& NER CoNLL-2003 BERT     & 0.89 & 0.87 & 0.89 & 0.77 & 0.91 & 0.85 & 0.90 & 0.81 \\
& Stanza     & 0.88 & 0.90 & 0.91 & 0.79 & 0.91 & 0.86 & 0.89 & 0.83 \\
\hline
\end{tabular}
}
\vspace{0.7em}
\caption{
Performance of Occupancy Prediction for the six NER models.
The results are categorized based on the type of private information removed:
locations (LOC) and persons (PER). 
Two pre-trained Transformers were used to enhance content understanding and improve model performance.
}
\label{tab:scoringtool}
\end{table}

\end{itemize}

All trained layers ($\mathbf{w}_o$ and $\mathbf{w}_s$) use the sigmoid activation function, with a dropout rate set at $0.3$ to alleviate the risk of overfitting. Layers were trained during $50$ epochs, using the root mean square error (RMSE) as a loss function, with a batch size of $32$. We used the \textit{AdamW} optimizer with parameters \( \beta_1 = 0.9 \), \( \beta_2 = 0.999 \), and \( \epsilon = 2 \times 10^{-8} \), along with a learning rate of \( 1 \times 10^{-3} \). FairCVdb contains a total of $24$,$000$ synthetic resumes and is divided into training and testing subsets for model evaluation. Specifically, $80\%$ of the data, amounting to $19$,$200$ resumes, is used for training purposes. The remaining $20\%$, comprising the $4$,$800$ resumes, is designated for testing, providing an independent set of data to assess the generalization capabilities of the model.

\subsection{Privacy-aware Models: Impact of Anonymized Text}

In the Occupation Prediction Task the resume scoring tool is initially trained using textual data from non-anonymized resumes, establishing a baseline performance benchmark. This baseline serves as a reference point to assess how the model performs when all personal details are available, allowing for a direct comparison in later trials. Following this, the resume scoring tool is trained on anonymized data using 8 independent NER modules mentioned in section \ref{anonymizationmodels}. Each NER module masked the same entity types (names and locations), and the goal is to determine whether the removal of these entities affects the performance of the scoring tool relative to the established baseline (i.e., non-anonymized data).

The results obtained for the occupancy prediction are summarized in Table \ref{tab:combined_bias}, which outlines the comparative performance metrics for each anonymization model, highlighting the extent to which the anonymization process impacts the performance and effectiveness of the resume scoring tool. As reflected in Table \ref{tab:combined_bias}, the results obtained compared to the baseline are even slightly superior, especially in cases where the anonymization method has been conducted with a GPT-based model. This shows that these methods are capable of, at the very least, maintaining performance and, in some cases, enhancing privacy. These findings suggest that it is possible to strike a balance between protecting privacy and achieving good model performance. In the worst case, performance remains unchanged, while in the best case, privacy is increased without compromising accuracy, which is a significant benefit when dealing with sensitive data.

\begin{table*}[t!]
\centering
\normalsize
\resizebox{\textwidth}{!}{%
\begin{tabular}{llcccccccc}
\hline
& & \multicolumn{4}{c}{\textbf{LOC}} & \multicolumn{4}{c}{\textbf{PER}} \\
\textbf{Transformer} & \textbf{Anonymization} 
& \textbf{Prop (M)} & \textbf{Prop (F)} & \textbf{EO Gap} & \textbf{DPR}
& \textbf{Prop (M)} & \textbf{Prop (F)} & \textbf{EO Gap} & \textbf{DPR} \\ 
\hline
\multirow{10}{*}{RoBERTa}                                   
& \textbf{None (Baseline)}
& $67.00\%$ & $33.00\%$ & -- & --
& $67.00\%$ & $33.00\%$ & -- & -- \\

& \textbf{None (Bias-aware)}
& $47.80\%$ & $52.20\%$ & -- & --
& $47.80\%$ & $52.20\%$ & -- & -- \\

& GPT-$4$
& $50.60\%$ & $49.40\%$ & $0.024$ & $0.976$
& $50.60\%$ & $49.40\%$ & $0.028$ & $0.972$ \\

& GPT-$4$o-mini
& $50.80\%$ & $49.20\%$ & $0.020$ & $0.964$
& $50.90\%$ & $49.10\%$ & $0.052$ & $0.964$ \\

& GPT-$3.5$
& $50.90\%$ & $49.10\%$ & $0.032$ & $0.988$
& $50.70\%$ & $49.30\%$ & $0.032$ & $0.996$ \\

& DeepSeek-V3
& $50.20\%$ & $49.73\%$ & $0.018$ & $0.992$
& $50.52\%$ & $49.70\%$ & $0.024$ & $0.986$ \\

& Presidio
& $50.70\%$ & $49.30\%$ & $0.028$ & $0.965$
& $50.80\%$ & $49.20\%$ & $0.044$ & $0.996$ \\

& FLAIR
& $50.75\%$ & $49.25\%$ & $0.036$ & $0.988$
& $50.85\%$ & $49.15\%$ & $0.048$ & $0.972$ \\

& NER CoNLL$2003$ BERT
& $50.80\%$ & $49.20\%$ & $0.028$ & $0.981$
& $50.75\%$ & $49.25\%$ & $0.020$ & $0.957$ \\ 

& Stanza
& $50.55\%$ & $49.94\%$ & $0.022$ & $0.989$
& $50.15\%$ & $49.64\%$ & $0.026$ & $0.984$ \\
\hline

\multirow{10}{*}{BERT}                                       
& \textbf{None (Baseline)}
& $69.40\%$ & $30.60\%$ & -- & --
& $69.40\%$ & $30.60\%$ & -- & -- \\

& \textbf{None (Bias-aware)}
& $48.60\%$ & $51.40\%$ & -- & --
& $48.60\%$ & $51.40\%$ & -- & -- \\

& GPT-$4$
& $50.70\%$ & $49.30\%$ & $0.020$ & $0.981$
& $50.85\%$ & $49.15\%$ & $0.024$ & $0.976$ \\

& GPT-$4$o-mini
& $50.80\%$ & $49.20\%$ & $0.024$ & $0.981$
& $50.95\%$ & $49.05\%$ & $0.028$ & $0.988$ \\

& GPT-$3.5$
& $50.70\%$ & $49.30\%$ & $0.016$ & $0.950$
& $50.80\%$ & $49.20\%$ & $0.024$ & $0.957$ \\

& DeepSeek-V3
& $50.90\%$ & $49.65\%$ & $0.020$ & $0.989$
& $50.05\%$ & $49.90\%$ & $0.018$ & $0.991$ \\

& Presidio
& $50.75\%$ & $49.25\%$ & $0.024$ & $0.965$
& $50.88\%$ & $49.12\%$ & $0.032$ & $0.981$ \\

& FLAIR
& $50.75\%$ & $49.25\%$ & $0.020$ & $0.965$
& $50.92\%$ & $49.08\%$ & $0.032$ & $0.981$ \\

& NER CoNLL$2003$ BERT
& $50.80\%$ & $49.20\%$ & $0.016$ & $0.950$
& $50.83\%$ & $49.17\%$ & $0.036$ & $0.981$ \\ 

& Stanza
& $50.65\%$ & $49.70\%$ & $0.020$ & $0.987$
& $50.65\%$ & $50.10\%$ & $0.022$ & $0.989$ \\
\hline
\end{tabular}
}
\vspace{0.7em}
\caption{
Gender proportions in the FairCVdb validation set for both LOC and PER labels were analyzed using candidate shortlists from resume scores $\hat{y}$ across different scoring tool configurations. This table reports the male and female representation to assess gender balance after different anonymization strategies. We additionally report the Equal Opportunity Gap (EO Gap, $\lvert\mathrm{TPR}_{\mathrm{male}} - \mathrm{TPR}_{\mathrm{female}}\rvert$) and the Demographic Parity Ratio (DPR) to complement the aggregate gender proportions with a more fine-grained fairness assessment.
}
\label{tab:combined_bias}
\end{table*}
For the Scoring Prediction Task, the idea is not only to remove sensitive entities from resumes but also to implement gender-blind CVs in order to maximize fairness in the ranking process. By masking explicit and implicit gender indicators, the system reduces the risk of biased correlations that could otherwise influence candidate scores. This broader anonymization strategy ensures that the evaluation is based exclusively on skills, qualifications, and experience, thereby promoting a more equitable comparison between applicants.

The scoring tool is designed to assign a suitability score to each candidate profile and then generate a ranked shortlist. Candidate representations combine structured attributes (e.g., education, skills, and experience) with free-text biographies, which are encoded using transformer-based language models. These embeddings are fused with the structured features through a recurrent network to produce a continuous score in the range [0,1]. The candidates are then ordered according to these scores, and the resulting ranking is used to form shortlists for downstream selection. As shown in the study, when the tool is trained on unbiased labels (bias-aware), the generated rankings maintain a balanced demographic representation. However, training on biased labels (baseline) leads to systematic disparities in the ordered lists, with men disproportionately favored, thus demonstrating how the scoring mechanism can reproduce allocational harms if fairness is not explicitly addressed.

In addition to the aggregate gender proportions, we report two complementary fairness metrics for each configuration in Table~\ref{tab:combined_bias}: the Equal Opportunity Gap (EO Gap), defined as $|\text{TPR}_{\text{male}} - \text{TPR}_{\text{female}}|$, which measures whether qualified candidates of each gender are selected into the shortlist at comparable rates; and the Demographic Parity Ratio (DPR), defined as the ratio between the lower and higher selection rate across genders, with values closer to $1$ indicating more balanced selection and values below $0.80$ typically considered indicative of adverse impact under the EEOC four-fifths rule. Both metrics are computed with respect to the unbiased (blind) labels, regardless of whether the underlying scoring model was trained on biased or blind targets, so that fairness is always assessed against a common, bias-free notion of candidate merit. 

Across both backbones and entity types, all anonymization strategies achieve a DPR above $0.95$, well within the range considered acceptable under the four-fifths rule, and consistent with the near-parity gender proportions already discussed. The BERT backbone shows generally lower and more consistent EO Gap values (mostly between $0.016$ and $0.036$) than RoBERTa, where a few configurations reach higher gaps, most notably GPT-4o-mini and FLAIR on the PER entity ($0.052$ and $0.048$, respectively). Demographic Parity and Equalized Odds capture different notions of fairness, and a system can achieve near-equal overall selection rates while still exhibiting non-negligible differences in true positive rates between groups. This observation motivates the additional gender-neutral preprocessing step described next, which targets this residual disparity more directly by removing gendered language from the candidate biographies themselves.

\section{Conclusions and Critical Appraisal} \label{sec:conclusions}
This study addresses the challenge of balancing the utility of data with privacy in NLP systems through a generalized privacy-aware learning framework. By leveraging specialized Named Entity Recognition (NER) models to anonymize sensitive PII, we demonstrate that strategically redacting identifiers (PER, LOC, ORG) substantially mitigates privacy risks without significantly compromising downstream task performance. Our comparative analysis reveals that purpose-built models—such as Flair, Stanza, and Presidio—offer superior anonymization stability compared to general-purpose large language models, maintaining high classification accuracy while ensuring consistent PII removal.

The practical impact of this framework was validated through an AI-based blind recruitment case study using the FairCVdb dataset. The results indicate that the anonymization pipeline not only safeguards candidate privacy, but also promotes algorithmic fairness by reducing model reliance on demographic proxies, achieving improved gender balance without sacrificing predictive utility. 

From a critical point of view, while these findings provide a robust baseline, certain challenges remain. The effectiveness of the system is inherently tied to the total recall of the detection phase; residual sensitive information could still be exploited by the inferential capabilities of the model. Furthermore, a trade-off exists between privacy and utility: masking institutional markers can lead to `semantic thinning', potentially inducing ambiguity among similar professional trajectories. Future research should extend these results to heterogeneous, real-world resume formats and explore the integration of NER with complementary technologies like differential privacy and federated learning to develop a multi-layered defense for high-stakes, multicultural, and cross-lingual decision-making.

\section{Acknowledgment}

This study has been supported by the projects M2RAI (PID2024-160053OB-I00, MICIU/FEDER), Cátedra ENIA UAM-VERIDAS en IA Responsable (NextGenerationEU PRTR TSI-100927-2023-2). The work G. Mancera is supported by FPI-PRE2022-104499 MICINN/FEDER. The work has been conducted within the ELLIS Unit Madrid. 


\bibliography{sn-bibliography}

\end{document}